\documentclass[]{template}
\usepackage{multirow}
\usepackage{array}
\usepackage{float}
\usepackage{placeins}
\usepackage{subcaption}
\usepackage{ragged2e}  
\usepackage{fontawesome5}
\usepackage{etoolbox}

\makeatletter
\patchcmd{\maketitle}{\rule{\textwidth}{1pt}}{\rule{\linewidth}{1pt}}{}{}
\makeatother

\definecolor{cuteal}{HTML}{0B7A75}
\definecolor{cugray}{HTML}{8F9BB3}
\definecolor{userbg}{HTML}{EFF1F5}
\definecolor{modelbg}{HTML}{E2F2F0}
\definecolor{otherbg}{HTML}{FBEAE6}
\newcommand{\best}[1]{\textbf{#1}}
\newcommand{\snd}[1]{\underline{#1}}
\graphicspath{{figures/}}

\hypersetup{colorlinks=true,linkcolor=compassblue,citecolor=compassblue,urlcolor=compassblue,
 pdftitle={Cutivis: A Multimodal System-1 Decision Model for Dermatological Disease Recognition and Diagnostic Support}}
\setlist{leftmargin=1.4em}

\newcommand{\bubble}[2]{
  \noindent\colorbox{#1}{\parbox{\dimexpr\linewidth-2\fboxsep\relax}{\footnotesize #2}}}
\newcommand{\case}[7]{%
  \par\noindent\begin{minipage}{\linewidth}%
  \begin{minipage}[t]{0.17\linewidth}\vspace{0pt}\centering
    \includegraphics[width=\linewidth,height=1.95cm,keepaspectratio]{cases/#1.jpg}
  \end{minipage}\hfill
  \begin{minipage}[t]{0.81\linewidth}\vspace{0pt}
    \bubble{userbg}{\textbf{#2\,$\cdot$\,User:} #3}\\[2pt]
    \bubble{modelbg}{\textbf{Cutivis:} #4\unskip\nobreak\hfil\penalty50\hskip1em\null\nobreak\hfil{\color{black!55}source label: \emph{#5}}\parfillskip=0pt\par}\\[2pt]
    \bubble{#7}{#6}
  \end{minipage}%
  \end{minipage}\par\vspace{5pt}}

\title{Cutivis: Multimodal Decision Making for Dermatological Disease Recognition and Diagnostic Support}

\providecommand{\textdagger}{\ensuremath{\dagger}}

\makeatletter
\renewcommand\AB@authnote[1]{}
\renewcommand\AB@affilnote[1]{}
\makeatother
\author{Shuming~Jiang\textsuperscript{\textdagger}}
\author{Hao~Xie\textsuperscript{\textdagger}}
\author{Xiandong~Li\textsuperscript{\textdagger}\textsuperscript{*}}
\author{Zheng~Zhang}
\author{Yiyi~Yao}
\author{Feng~Tang}
\author{Luning~Wang}
\author{Shiao~Xie}
\author{Siyu~Chen}
\author{Yujin~Wang}
\author{Jin~Bu}
\author{Jianwei Lv}
\author{Bo~Yuan\textsuperscript{*}}
\affil{Baidu}

\begin{abstract}

Skin diseases are common, and patients often assess skin lesions themselves before deciding whether to seek medical care. We frame this initial assessment as a set of closed-ended questions about a dermatological photograph, each requiring an answer together with an associated confidence. In this work, we present \textbf{Cutivis}, the first decision model specialized for dermatology. It is obtained by further post-training JEV-27B-VL, a decision model built on the Qwen3.8-27B backbone. For each user-submitted image-based query, Cutivis computes a probability distribution over the candidate answers in a single causal forward pass. We evaluate Cutivis on six question types built from Derm1M: three in a multiple-choice format and three in a yes/no format. Extensive experiments demonstrate that our Cutivis achieves the highest overall accuracy in both formats and the best calibration across all reported calibration metrics. Moreover, under an answer-or-defer rule, Cutivis answers only the 50\% of multiple-choice questions for which its predictions have the highest confidence, achieving 98.96\% accuracy on this subset. For the remaining questions, it recommends clinical consultation. These findings suggest that confidence-guided responses could support dermatological triage and help patients with mild skin conditions assess and manage their symptoms.
\end{abstract}
\begin{document}
\maketitle
\footnotetext[2]{\,Equal contribution. E-mails: 1663852241qwe@gmail.com \& royalleo007@gmail.com}
\footnotetext[1]{\,Corresponding authors and program leaders. E-mails: lxdphys@gmail.com \& 91bo.yuan@gmail.com}

\par\addvspace{1.2\baselineskip}
\noindent\begin{minipage}{\linewidth}
\small\RaggedRight
\faGithub\hspace{0.45em}
Code: \url{https://github.com/Cutivis-Team/Cutivis}\\[0.5ex]
\raisebox{-0.2ex}{\includegraphics[height=1em]{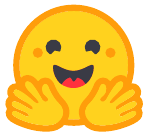}}\hspace{0.45em}
Models: \url{https://huggingface.co/Cutivis-Team/Cutivis}
\end{minipage}
\par\addvspace{0.8\baselineskip}

\section{Introduction}

Skin diseases are among the most prevalent diseases worldwide. According to statistics, skin diseases are the fourth leading cause of non-fatal disease burden, and fungal skin diseases and acne are among the ten most common diseases~\citep{hay2014burden, karimkhani2017gbd}.
Most of these problems are first handled outside the clinic. The large majority of people with a skin problem self-medicate or consult a community pharmacist before seeking medical advice~\citep{schofield2009hcna}. Many common dermatological conditions also resolve on their own. For example, acute urticaria subsides within six weeks and usually needs no diagnostic work-up beyond the history~\citep{zuberbier2022urticaria} and molluscum contagiosum in children can be cleared spontaneously after 13.3 months on average~\citep{olsen2015molluscum}. Therefore, for a person who notices a lesion, the first decision is whether he/she needs to see a doctor, and this decision shapes how patients reach care and how clinics triage them.
This pre-treat judgment generally consists of a series of closed questions about a dermatological photograph. \textit{``Is this skin normal? Does the lesion belong to the fungal group? Is it tinea corporis, and if not, which of a few similar conditions is it?''} Each question comes with its own candidates, and the useful output is the answer together with its confidence. A highly confident answer gives the user a direct judgment, while an uncertain one reminds patients that a clinician should see the lesion.

However, judging dermatological photographs is a long-tailed and fine-grained problem: hundreds of dermatological conditions share a small set of visual primitives such as erythema, scale, papules and pigment, and many differ only in subtle morphology or skin surface~\citep{esteva2017, groh2021, liu2020derm}. Prior dermatology systems are typically flat classifiers over a fixed disease set~\citep{esteva2017, han2018, tschandl2018}, so an application cannot restrict the decision to its own shortlist, verify a single hypothesis, or decide the coarse group before the fine condition. Generative multimodal models answer such questions in free text, which must be parsed into a decision and is sensitive to option wording and order~\citep{zheng2024mcq, pezeshkpour2024}. More recently, System-1 decision models match the format of these questions directly. Their typed interfaces for yes/no and choice questions return candidate probabilities from one forward pass~\citep{jev2026, interndecision2026}, and RLCD trains them with proper scoring rules to keep their confidence calibrated~\citep{gao2026rlcd}. The JEV family provides a general-purpose decision backbone~\citep{jev2026}. However, a need for efficient decision models on dermatological questions that can preserve the capabilities of pretrained multimodal language models while providing structured outputs deserves to be explored.

Motivated by these, we introduce \textbf{Cutivis}, a dermatology decision model for pre-treat assessment. Cutivis is trained with a supervised stage on the decision readout, and calibrated at the readout with a slot bias and per-question type temperatures. It covers 149 dermatological conditions in nine groups. Given a dermatological photograph, Cutivis answers one question per forward pass with no text generated. To be specific, three question types ask for a choice: the group among nine, the condition within a group, and one of $K$ supplied candidates. Three ask for a yes/no answer, ordered from coarse to fine: whether the skin is normal, whether the lesion belongs to a given group, and whether it is a given condition. An answer-or-defer rule returns a direct judgment when the confidence reaches a threshold and suggests the intervention of a clinician otherwise.
Compared with the zero-shot backbone, four open decision models and three closed multimodal models on identical questions, Our Cutivis achieves the highest overall accuracy for both question formats and the best calibration on every reported metric. Moreover, when Cutivis answers the 50\% most confident choice questions and defers the rest, it reaches 98.96\% accuracy on the answered questions. These results demonstrate that Cutivis is capable of settling a large share of everyday dermatological questions directly and routing the uncertain ones to a clinician, which gives patients a reliable first judgment and supports triage before the treatment.

Our contributions are summarized as follows:
\begin{itemize}
\item We present \textbf{Cutivis}, a dermatology decision model for pre-treat assessment that scores the supplied candidates in one causal forward pass. A trained 24-dim slot bias and per-question type temperatures are utilized to calibrate its confidence and an answer-or-defer rule that turns this confidence into a direct judgment or a suggestion to see a doctor.
\item We build a multi-task evaluation of six question types, three with \texttt{choice} answers and three with \texttt{yes/no} answers, generated from condition labels and their groups on a large-scale vision-language preprocessed dataset with 149 conditions for dermatology.
\item To the best of our knowledge, Cutivis is the first decision model specialized for dermatology. Cutivis adapts the typed decision interface to dermatological photographs and plays a concrete and important role in dermatological triage and referral for better diagnostic support.

\end{itemize}

\section{Related Work}

\subsection{Decision Models}
Recent work replaces free-text generation with explicit decision interfaces and probabilistic outputs. Typed interfaces display choice, score and yes/no (\texttt{noul}) decisions~\citep{jev2026}, and open implementations differ in attention, readout, and whether they score multiple questions together~\citep{interndecision2026, xingvl2026, d3turbo2026, amos2026, valen2026}. Intern-Decision reads native head logits of the language model immediately before each field's decision placeholder in an assistant JSON skeleton and scores multiple fields in one causal forward pass, while our Cutivis reads verbalizer logits at the final prompt position and adds a learned slot bias to score one question per pass.
During training, RLCD reads the answer distribution the model commits to and scores it with a strict scoring rule~\citep{gao2026rlcd}. A correctness reward makes the model overconfident, and a recipe that first calibrates the readout and then reinforces the reasoning keeps the confidence calibrated~\citep{gao2026rlcd}. Some work rewards verbalized confidence with the Brier score~\citep{damani2025rlcr}. Cutivis brings this typed decision interface to dermatology and adapts it to skin photographs.

\subsection{Dermatological AI and Pre-treat Triage} 
Deep-learning systems for dermatology typically train a flat classifier over a fixed taxonomy~\citep{esteva2017, han2018, tschandl2018, groh2021}, driven by large curated challenges and datasets~\citep{codella2018, rotemberg2021}, and differential-diagnosis systems rank many conditions for one case~\citep{liu2020derm}. Vision-language backbones~\citep{radford2021clip, liu2023llava, bai2023qwenvl} and medical foundation models~\citep{moor2023, tu2024, li2023llavamed} fold imaging into a single multimodal interface. AI support has also reached the stage where patients first seek help. In dermatology practices, AI assistance raises the agreement of primary physicians with a dermatologist panel from 48\% to 58\%~\citep{jain2021teleai}. Consumer smartphone apps that assess skin cancer risk from photographs are widely available, and a systematic review found the evidence on their accuracy small and of low methodological quality~\citep{freeman2020apps}. Performance disparities across skin tones~\citep{daneshjou2022} further call for calibration assessment and explicit reporting of the evaluation distribution. Cutivis addresses the pre-treat step of this pathway with closed questions over supplied candidates and calibrated confidence.

\subsection{Calibration and Selective Prediction} 
Temperature scaling reduces the overconfidence of networks~\citep{guo2017}, and strictly proper scoring rules such as the Brier score reward calibrated forecasts~\citep{brier1950, gneiting2007}. Deep ensembles provide uncertainty estimates at higher computational cost~\citep{lakshminarayanan2017}, and architecture and pre-training scale also affect calibration~\citep{minderer2021}.
Selective prediction trades coverage for accuracy by rejecting uncertain inputs~\citep{chow1970, geifman2017}, the maximum softmax probability is a strong baseline for flagging likely errors~\citep{hendrycks2017}, and learning to defer optimizes the handoff to a human expert~\citep{mozannar2020}. Cutivis uses its maximum candidate probability in an answer-or-defer rule, where deferral corresponds to recommending a clinician.

\section{Method}\label{sec:method}

\begin{figure}[t]
\centering
\includegraphics[width=\textwidth]{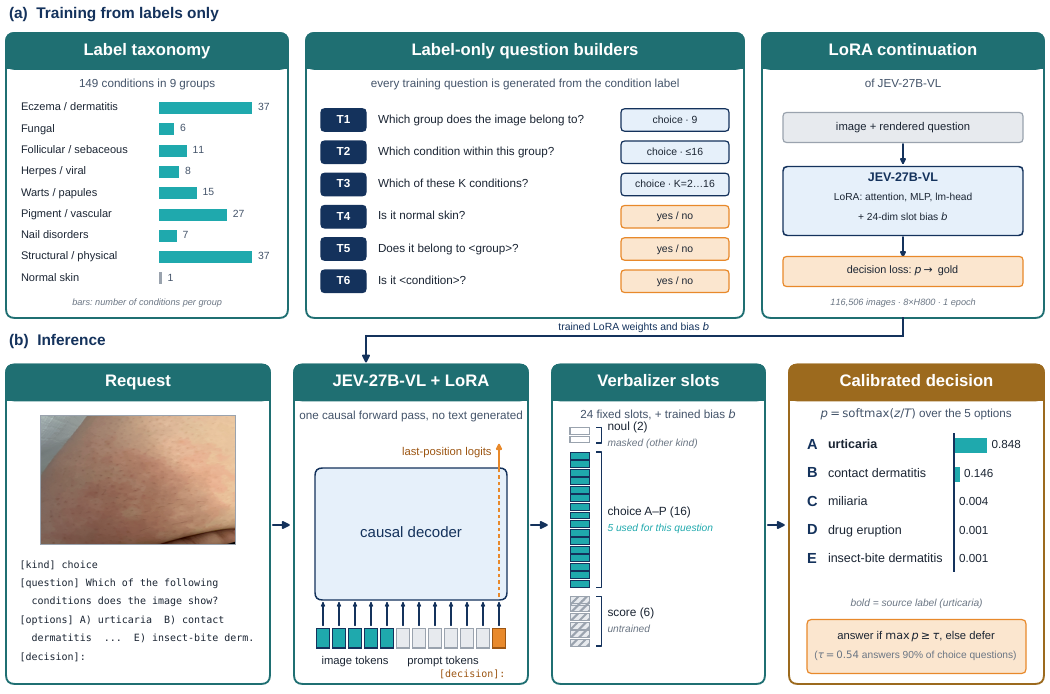}
\caption{Overview of Cutivis. (a)~Training: the 149 conditions and their nine groups define six question types, three in a multiple-choice format and three in a yes/no format, all generated from the condition label alone. A LoRA continuation of JEV-27B-VL and a 24-dim slot bias are trained on these questions with a decision loss. (b)~Inference on a real request: a public Derm1M photograph (source label: urticaria) and a 5-way question whose candidates are five related conditions from the same group are rendered as image tokens followed by prompt tokens that end with the decision marker. One causal forward pass produces the logits at that last position. The verbalizer head has 24 fixed slots, a {choice} question uses the choice slots (5 of 16 here), the 2 yes/no slots are masked and the 6 ordinal slots are untrained. A per-question type temperature turns the slot scores into a distribution over the five options (the values are the model's actual output for this image), and a threshold on the top probability decides between answering and deferring to a clinician.}
\label{fig:overview}
\end{figure}

Cutivis answers a question about a dermatological photograph by returning a probability for each candidate answer supplied with the question. It uses the decision readout of JEV-27B-VL, built on the Qwen3.8-27B backbone, trains that readout with supervised fine-tuning, and fits one temperature per question type on validation data. We also try a reinforcement-learning stage on top of the supervised model. The complete process is shown in Figure~\ref{fig:overview}.

\subsection{Problem Definition}\label{sec:setting}
A question $x$ consists of a dermatological photograph, a question text and $K$ candidate answers $o_1,\dots,o_K$, with $K\le 16$ for choice questions and $K=2$ for yes/no questions. The gold answer is $y$.
Following the System-1 decision paradigm~\citep{jev2026,jev27bvl}, the model does not generate text, but reads a probability distribution $u(x)\in\Delta_K$ over the candidates at the decision marker in a single forward pass. This paradigm has since been adopted by other decision models and benchmarks~\citep{interndecision2026,generaldecision2026,jevbench2026}. The answer is $\hat{y}=\mathop{\arg\max}\limits_i u_i(x)$ and its confidence is $c(x)=\max\limits_i u_i(x), i \in \{1,...,K\}$, so one forward pass yields both.

\subsection{Decision Readout}\label{sec:readout}
Cutivis inherits the verbalizer head of JEV-27B-VL~\citep{jev27bvl}, which maps the logits at the final prompt position into 24 fixed slots: 2 {noul} slots (for yes/no judgments), 16 {choice} slots (A--P) and 6 ordinal {score} slots, the last of which are not trained. The prompt follows the native JEV decision format with the image followed by a fixed neutral statement. It lists the question kind $k$, the image $I$ with its neutral statement $s$, the question text $q$ and the lettered options $o_i$, and ends with the decision marker:
\begin{equation}
\pi(x)=\mathtt{[kind]}\;k\;\;\mathtt{[state]}\;I\,s\;\;\mathtt{[question]}\;q\;\;\mathtt{[options]}\;o_1\,\cdots\,o_K\;\;\mathtt{[decision]}
\end{equation}
where $s$ is the fixed sentence ``a dermatology photograph of a skin lesion''.

A token-level alignment check ensures that the prompt matches the native input path of the backbone. Let $h(x)\in\mathbb{R}^{|V|}$ be the logits at the last position of $\pi(x)$, and let candidate $o_i$ be bound to slot $s_i$ with vocabulary token $v_{s_i}$. The readout distribution is the softmax of the slot scores over the $K$ candidates of the question,
\begin{equation}
u_i(x)=\frac{\exp\!\big((h_{v_{s_i}}(x)+b_{s_i})/T_{\text{type}}\big)}{\sum_{j=1}^{K}\exp\!\big((h_{v_{s_j}}(x)+b_{s_j})/T_{\text{type}}\big)},
\end{equation}
where $b$ is a 24-dimensional slot bias trained jointly with the LoRA weights and $T_{\text{type}}$ is a temperature for the question type (choice or yes/no). After supervised training, we fit one temperature per question type on validation data by minimizing the NLL~\citep{guo2017}, which gives $T=1.049$ for choice and $T=1.072$ for yes/no questions. Temperature scaling preserves the argmax, so it leaves accuracy unchanged and only moves the probabilities closer to the observed accuracy. Given a threshold $\tau$, Cutivis answers when $c(x)\ge\tau$ and otherwise recommends seeking medical care~\citep{chow1970, geifman2017}, and the threshold is chosen on validation data for a target coverage. In a practical agent workflow, deferred questions can also be passed to a larger model~\citep{interndecision2026}.

\subsection{Supervised Fine-tuning}\label{sec:sft}
We continue the training of JEV-27B-VL with LoRA~\citep{hu2022lora} on the attention and MLP projections and the language modeling (LM) head, and train the slot bias $b$ together with them. The loss acts on the readout distribution: it applies a softmax over the candidate slots of the question, with all other slots masked, and takes the cross-entropy with the gold answer.

\subsection{Reinforcement Learning with RLCD}\label{sec:rlcd}
Reinforcement learning with a correctness reward drives a decision model toward its most likely answer and makes it overconfident. RLCD~\citep{gao2026rlcd} instead rewards a proper score of the reported distribution. We use the shifted, negated Brier score
\begin{equation}
J(u,y) = 1-\lVert u-e_y\rVert_2^2,
\end{equation}
where $e_y$ is the one-hot vector of the gold answer. Its expectation under the outcome distribution $q(\cdot\mid x)$ is uniquely maximized at $u=q$~\citep{brier1950,gneiting2007}, so maximizing it yields calibrated probabilities.

The previous method targets text reasoning models that write a rationale before answering, while our task has no rationale, so the setting differs. We follow the implementation of Valen~\citep{valen2026}. Starting from the supervised checkpoint, we apply group-relative policy optimization~\citep{shao2024grpo} directly to the candidate distribution, with a group of 16 samples per question, a PPO clip of 0.2, a KL coefficient of 0.02, and the Brier score in the reward function.
\section{Experiments}\label{sec:experiments}

\subsection{Experimental Setup}\label{sec:setup}

\paragraph{Data.}\label{sec:data}
Cutivis is trained and evaluated on images built from Derm1M~\citep{yan2025derm1m}, a large-scale vision-language dataset for dermatology. Each image we use is represented by one disease term. Retaining terms with at least 5 images yields a vocabulary of 149 conditions covering common eczema and dermatitis, fungal, viral, wart, pigment/vascular, nail and structural presentations, and these conditions form 9 groups ranging from 1 to 37 members.
To remove photographs that recur under different filenames or resolutions, we group images by matching an ID key, the SHA-1 of the image bytes, or a 64-bit perceptual dHash in a single union-find. The dHash rule uses Hamming distance $\le 3$, retrieved through 4$\times$16-bit banding, which guarantees retrieval of every match within 3 bits. Then, we stratify by condition and hold out 4\% per condition for validation, which obtains 116{,}506 training and 4{,}847 validation images. Validation covers 118 of the 149 conditions. 

\begin{table}[t]\centering\small
\caption{Multi-task evaluation of six question types. All are generated from the label taxonomy alone. Positive rates are measured on validation.}
\label{tab:tasks}
\begin{tabular}{llp{8.2cm}}
\toprule
Task & Type & Construction \\
\midrule
T1 & choice (9-way) & which group \\
T2 & choice ($\le$16) & which condition within the group (at most 16 options) \\
T3 & choice ($K$-way) & $K$ candidates drawn from the full label vocabulary. $K\in\{2,3,4,5,6,8,10,12,16\}$. For $K\ge3$, about half of the distractors are hard negatives from the same group \\
T4 & yes/no & ``is it normal skin?'', up-weighted for normal-skin images (43.3\% yes) \\
T5 & yes/no & ``does it belong to \textit{<group>}?'', balanced (51.1\% yes) \\
T6 & yes/no & ``is it \textit{<condition>}?'', balanced (49.9\% yes), negatives biased to the same group \\
\bottomrule
\end{tabular}
\end{table}

\paragraph{Task Construction.}\label{sec:tasks}
All questions are generated from the condition labels and their groups, so they need no annotation beyond the condition name and its group. The six question types follow the order of a pre-treat assessment, which is shown in Table~\ref{tab:tasks}. T1-T3 ask for a choice among supplied candidates. T4-T6 ask for a yes/no answer and move from coarse to fine: whether the skin is normal, whether the lesion belongs to a given group, and whether it is a given condition. Every question is checked to have 2-16 unique options. The training process uses about 1.1 questions per image, and validation uses 3 questions per image, which gives 14{,}541 validation questions (9{,}628 choice and 4{,}913 yes/no).

The option limit follows from the decision readout. The verbalizer head has 16 choice slots, so every choice question lists at most 16 options. This limit matters for T2, because the 9 groups range from 1 to 37 members. Groups with 2 to 16 members list all of them as options, while a larger group lists the correct condition together with 15 same-group distractors. T2 is not available for the single-member group (normal skin). T3 respects the same limit through its largest size $K=16$.
Moreover, the three yes/no types control the share of positive answers, so that answering always ``yes'' or always ``no'' earns little credit. A question is positive when it distinguishes the image's true group or condition and negative when it distinguishes another one. 
We ensure that no yes/no type collapses to a single answer and that T5 and T6 are balanced, with 51.1\% and 49.9\% of their validation questions positive; T4 up-weights normal-skin images, raising its positive rate to 43.3\%.

\paragraph{Baselines.}\label{sec:baselines}
We compare our Cutivis with the zero-shot backbone, four open decision models and three closed multimodal models. Zero-shot JEV is the original backbone answering the identical questions~\citep{jev27bvl}. Four open multimodal decision models include Intern-Decision-4B~\citep{interndecision2026}, Xing-VL2.0-Decision~\citep{xingvl2026}, d3-turbo~\citep{d3turbo2026} and amos-1-large~\citep{amos2026}. Xing-VL2.0-Decision, d3-turbo and amos-1-large are 27B models and Intern-Decision-4B is smaller. Each model receives the same neutral case statement (``a dermatology photograph of a skin lesion''), the same question text and the same option strings, and all run without dermatology-specific tuning. We further query three closed multimodal models through their APIs: Doubao-Seed-2.1-Pro, GPT-6 and Qwen3.8-Max. Each receives the question, the lettered options and the instruction to answer with the option letter only (yes or no for binary questions), and its generated answer is parsed. The closed models expose no probabilities, so they are only used for accuracy comparisons.

\paragraph{Evaluation Metrics.}\label{sec:metrics}
We report accuracy on hard labels, expected calibration error (ECE) with 15 equal-width bins~\citep{naeini2015}, the multi-class Brier score $\frac{1}{n}\sum_q\sum_i (u_{q,i}-y_{q,i})^2$ with range $[0,2]$~\citep{brier1950}, negative log-likelihood (NLL) as the mean $-\log u_{q,\text{gold}}$, and yes/no AUC. For each model that exposes probabilities, we fit a temperature per question type on validation. Answer-or-defer performance is measured with question-level coverage--accuracy curves that rank questions by their maximum candidate probability.

\subsection{Results}\label{sec:results}

\paragraph{Task Accuracy.}\label{sec:main}
\begin{table}[!t]\centering\small
\caption{Task accuracy (\%) on identical questions. The best and the second-best are in bold and underlined, respectively. \emph{Baseline} is the uniform-guessing rate for choice questions and the majority-class rate for yes/no questions (pooled across the three yes/no types for the {All} column), while $n$ is the number of validation questions. $^\dagger$ means that closed models generate an answer that is parsed, and accuracy is over the questions with a valid answer.}\label{tab:main}
\setlength{\tabcolsep}{4.6pt}
\begin{tabular}{lrrrrrrrr}
\toprule
& \multicolumn{6}{c}{Task} & \multicolumn{2}{c}{All} \\
\cmidrule(lr){2-7}\cmidrule(lr){8-9}
Model & T1 & T2 & T3 & T4 & T5 & T6 & Choice & Yes/no \\
\midrule
$n$                          & 2{,}639 & 2{,}955 & 4{,}034 & 714 & 968 & 3{,}231 & 9{,}628 & 4{,}913 \\
Baseline                     & 11.1 & 8.0 & 20.3 & 56.7 & 51.1 & 50.1 & 14.0 & 50.8 \\
\midrule
Zero-shot JEV-27B            & 55.40 & 58.07 & 78.01 & 82.35 & 76.55 & 76.29 & 65.69 & 77.22 \\
Intern-Decision-4B           & 69.76 & 51.34 & 70.00 & \snd{86.41} & 83.37 & 77.62 & 64.21 & 80.03 \\
Xing-VL2.0-Decision          & 62.49 & 53.37 & 74.17 & 83.47 & 79.34 & 81.37 & 64.58 & 81.27 \\
d3-turbo                     & 56.80 & 53.94 & 71.96 & 82.77 & 81.40 & 79.05 & 62.28 & 80.05 \\
amos-1-large                 & \best{87.84} & \snd{71.20} & \snd{83.89} & 83.61 & \best{91.63} & \snd{89.29} & \snd{81.08} & \snd{88.93} \\
\midrule
Doubao-Seed-2.1-Pro$^\dagger$ & 62.36 & 55.40 & 76.57 & 77.86 & 81.75 & 82.58 & 66.18 & 81.73 \\
GPT-6$^\dagger$              & 62.00 & 50.56 & 71.60 & 71.71 & 80.25 & 82.66 & 62.52 & 80.59 \\
Qwen3.8-Max$^\dagger$        & 66.15 & 57.13 & 77.53 & 86.30 & 83.95 & 83.78 & 68.16 & 84.20 \\
\midrule
\textbf{Cutivis}             & \snd{74.12} & \best{81.83} & \best{93.63} & \best{90.34} & \snd{90.50} & \best{95.45} & \best{84.66} & \best{93.73} \\
\bottomrule
\end{tabular}
\end{table}

\begin{figure}[t]
\centering
\includegraphics[width=0.9\textwidth]{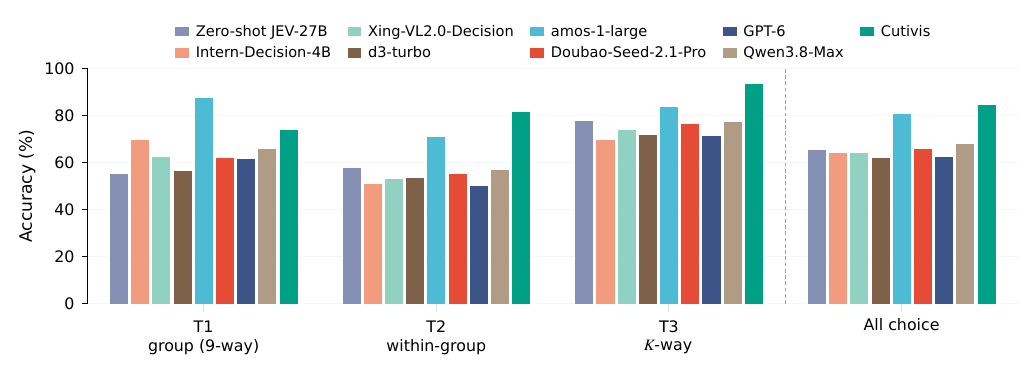}\\[4pt]
\includegraphics[width=0.9\textwidth]{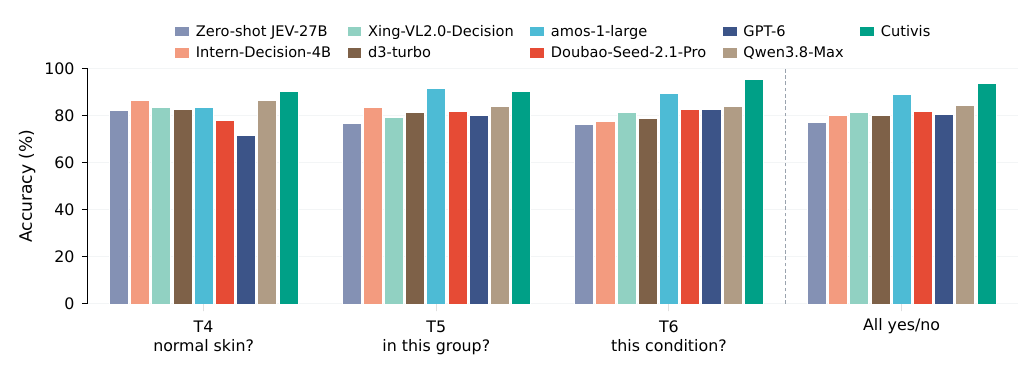}
\caption{Accuracy comparison by task for the zero-shot backbone, four open decision models, three closed models and our Cutivis on identical questions. Top: choice questions (T1--T3 and all choice). Bottom: yes/no questions (T4--T6 and all yes/no).}
\label{fig:main}
\end{figure}

As shown in Table~\ref{tab:main}, our Cutivis achieves the highest choice accuracy (84.66\%) and improves it by +18.97 points over the zero-shot backbone, by +3.58 over the strongest open model, amos-1-large, and by +16.50 over the strongest closed model, Qwen3.8-Max. When it comes to yes/no questions, the gains are +16.51 over the backbone, +4.80 over amos-1-large and +9.53 over Qwen3.8-Max. We also visualize comparison results in Figure~\ref{fig:main}. Across all tasks, Cutivis achieves the best result on four of the six tasks: T2, T3, T4 and T6. The largest gap is on T2, the within-group fine discrimination, where Cutivis reaches 81.83\% against 71.20\% for amos-1-large and 50.56-57.13\% for the closed models and the other open models, showing the benefit of domain training for fine-grained discrimination.

Moreover, it can be observed that amos-1-large is ahead of Cutivis on the two group-level questions, with 87.84\% against 74.12\% on T1 and 91.63\% against 90.50\% on T5. Both questions carry a long description of a group's members: in T1 this description forms the options, and in T5 it forms the question text, with options of only ``true'' and ``false''. On the remaining choice questions, whose options are short condition names, Cutivis leads at every task, while on T1 the order reverses (74.12\% against 87.84\%). 

\begin{table}[!t]\centering\small
\caption{Calibration on validation. Lower is better except AUC. Temperatures are fit on validation for all models. ECE uses 15 equal-width bins, while Brier is the multi-class sum form.}\label{tab:calib}
\begin{tabular}{llrrrr}
\toprule
Questions & Model & ECE (\%) & Brier & NLL & AUC \\
\midrule
Choice & Zero-shot JEV-27B      & 3.92 & 0.4768 & 1.0219 & --- \\
Choice & Intern-Decision-4B     & 2.19 & 0.4804 & 1.0682 & --- \\
Choice & Xing-VL2.0-Decision    & 2.65 & 0.4739 & 0.9899 & --- \\
Choice & d3-turbo               & 4.09 & 0.4970 & 1.0373 & --- \\
Choice & amos-1-large           & 2.37 & 0.2745 & 0.5560 & --- \\
Choice & \textbf{Cutivis}       & \best{0.92} & \best{0.2170} & \best{0.4173} & --- \\
\midrule
Yes/no & Zero-shot JEV-27B      & 2.71 & 0.2960 & 0.4458 & 0.907 \\
Yes/no & Intern-Decision-4B     & 1.88 & 0.2703 & 0.4182 & 0.912 \\
Yes/no & Xing-VL2.0-Decision    & 1.64 & 0.2538 & 0.3944 & 0.910 \\
Yes/no & d3-turbo               & 2.53 & 0.2640 & 0.4050 & 0.906 \\
Yes/no & amos-1-large           & 1.31 & 0.1553 & 0.2527 & 0.972 \\
Yes/no & \textbf{Cutivis}       & \best{0.74} & \best{0.0951} & \best{0.1636} & \best{0.982} \\
\bottomrule
\end{tabular}
\end{table}

\paragraph{Calibration Quality.}

Table~\ref{tab:calib} reports probability quality for all six models that expose candidate probabilities. On choice questions, Cutivis has the lowest ECE of 0.92\%, against 2.19-4.09\% for the zero-shot backbone and the four open models. The metrics, Brier and NLL, are 21\% and 25\% lower than those of amos-1-large (0.27 and 0.56), and even less than half of those of the zero-shot backbone and the other three open models. Moreover, on yes/no questions, Cutivis also has the lowest ECE, at 0.74\% against 1.31-2.71\%, and the highest AUC of 0.982.

\begin{figure}[t]
\centering
\includegraphics[width=0.95\textwidth]{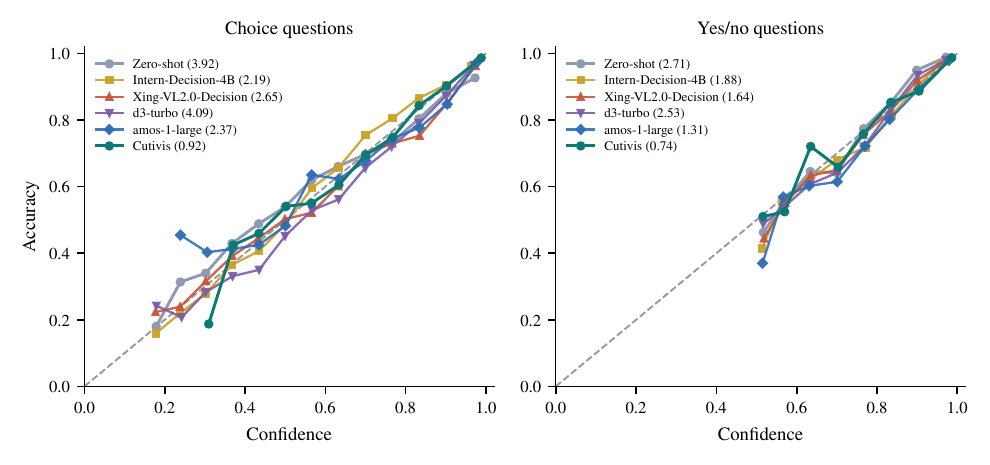}
\caption{Reliability diagrams on validation (15 equal-width bins, bins with fewer than 20 predictions are not drawn. ECE (\%) in the legend). Cutivis follows the diagonal for both choice and yes/no questions.}
\label{fig:reliability}
\end{figure}

Figure~\ref{fig:reliability} plots accuracy against confidence in the same 15 bins. Cutivis tracks the diagonal over the range that carries almost all of its predictions.
The visible deviations occur in those sparse low-confidence bins, which a confidence-based deferral rule removes first. The uncalibrated choice ECE is 1.23\%, and the fitted temperature (1.049 for choice, 1.072 for yes/no) reduces it to 0.92\% without changing any argmax setting. A confidence that matches the accuracy closely is what the answer-or-defer rule needs, and the evaluation of this rule can be found below.

\paragraph{Number of $K$ Candidates.}

\begin{table}[!t]\centering\small
\caption{T3 accuracy (\%) by number of options $K$ (about 450 questions per $K$).}\label{tab:kway}
\setlength{\tabcolsep}{4.5pt}
\begin{tabular}{lrrrrrrrrr}
\toprule
$K$ & 2 & 3 & 4 & 5 & 6 & 8 & 10 & 12 & 16 \\
\midrule
Chance             & 50.00 & 33.33 & 25.00 & 20.00 & 16.67 & 12.50 & 10.00 & 8.33 & 6.25 \\
Zero-shot JEV-27B  & 96.09 & 89.93 & 85.55 & 79.19 & 82.21 & 71.43 & 65.37 & 63.62 & 67.57 \\
Intern-Decision-4B & 91.09 & 82.06 & 79.13 & 70.25 & 74.10 & 66.81 & 57.80 & 53.05 & 54.60 \\
Xing-VL2.0-Decision & 94.78 & 86.21 & 81.88 & 75.84 & 76.80 & 69.33 & 63.66 & 59.62 & 58.58 \\
d3-turbo           & 94.57 & 83.59 & 80.96 & 72.71 & 72.97 & 65.97 & 62.20 & 57.51 & 56.49 \\
amos-1-large       & 97.17 & 91.25 & 88.07 & 83.45 & 86.26 & 80.04 & 80.00 & 73.94 & 74.48 \\
\textbf{Cutivis}   & \best{99.35} & \best{98.03} & \best{97.02} & \best{95.08} & \best{96.40} & \best{91.81} & \best{89.76} & \best{87.56} & \best{87.45} \\
\bottomrule
\end{tabular}
\end{table}

\begin{figure}[t]
\centering
\begin{subfigure}[t]{0.49\textwidth}\centering
\includegraphics[width=\linewidth]{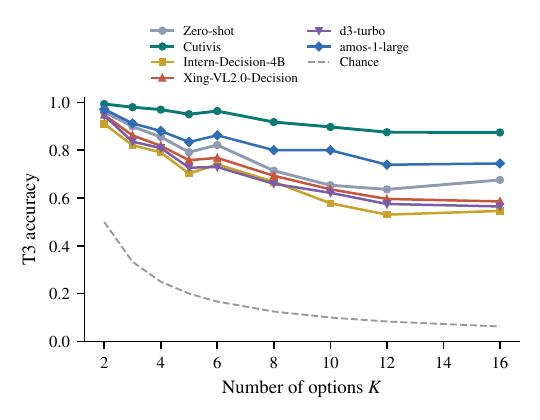}
\caption{T3 accuracy versus the number of options $K$.}\label{fig:kway}
\end{subfigure}\hfill
\begin{subfigure}[t]{0.49\textwidth}\centering
\includegraphics[width=\linewidth]{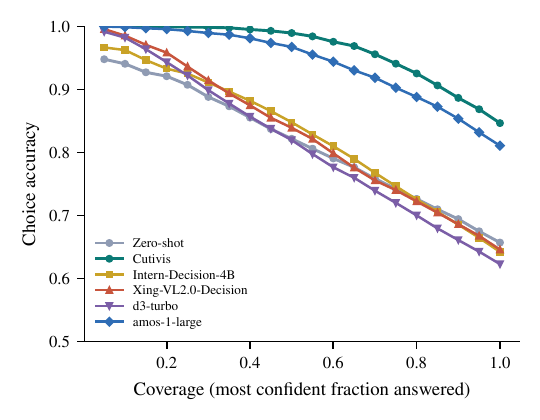}
\caption{Coverage-accuracy for choice questions.}\label{fig:selective}
\end{subfigure}
\caption{(a) Accuracy degrades gracefully as the option set grows. At $K=16$, Cutivis reaches 87.45\% with a 6.25\% chance rate. (b) Confidence-ranked selective prediction (Section~\ref{sec:selective}).}
\end{figure}

In T3, we make a choice among $K$ candidates drawn from the full label vocabulary; for $K\ge3$, about half of the distractors are hard negatives from the same group. As shown in Table~\ref{tab:kway} and Figure~\ref{fig:kway}, accuracy generally decreases as $K$ grows, and our Cutivis leads at every reported candidate count. Its margin against amos-1-large is 2.18 points at $K=2$ and 12.97 at $K=16$, and Cutivis even exceeds 28 points at $K=16$ against the other open models. For pre-treat use, these results mean that a caller can pass a longer shortlist with a moderate loss in accuracy, since our Cutivis still answers 87.45\% of questions correctly at $K=16$.

\paragraph{Answer-or-defer Rule.}\label{sec:selective}

\begin{table}[!htb]\centering\small
\caption{Coverage-accuracy on choice questions ($n=9{,}628$). Questions are ranked by each model's top probability. Each cell gives the accuracy (\%) on the answered questions and the probability threshold at which that model reaches the stated coverage in parentheses.}\label{tab:sel}
\begin{tabular}{lcccc}
\toprule
& \multicolumn{4}{c}{Coverage} \\
\cmidrule(lr){2-5}
Model & 100\% & 90\% & 80\% & 50\% \\
\midrule
Zero-shot JEV-27B   & 65.69 (0.14) & 69.42 (0.33) & 72.63 (0.41) & 82.18 (0.64) \\
Intern-Decision-4B  & 64.21 (0.14) & 68.54 (0.33) & 72.54 (0.41) & 84.79 (0.63) \\
Xing-VL2.0-Decision & 64.58 (0.11) & 68.61 (0.33) & 72.23 (0.42) & 83.92 (0.67) \\
d3-turbo            & 62.28 (0.11) & 66.09 (0.37) & 70.01 (0.45) & 81.97 (0.67) \\
amos-1-large        & 81.08 (0.17) & 85.37 (0.49) & 88.81 (0.62) & 96.76 (0.92) \\
\textbf{Cutivis}    & \best{84.66} (0.22) & \best{88.67} (0.54) & \best{92.55} (0.66) & \best{98.96} (0.94) \\
\bottomrule
\end{tabular}
\end{table}

Calibrated probabilities can be used to define a confidence-based diagnostic-support protocol, answer-or-defer rule: answer questions above a chosen threshold and defer the remaining questions to a clinician~\citep{geifman2017}. Ranking choice questions by the top probability and retaining only the most confident fraction gives the coverage-accuracy curve in Figure~\ref{fig:selective}. Table~\ref{tab:sel} further lists operating points. Each model is ranked by its own calibrated probabilities, so each has its own threshold at a given coverage.

Cutivis leads at every reported operating point. To be specific, deferring the least-confident half of the choice questions leaves Cutivis at 98.96\% accuracy on the answered questions, compared with 96.76\% for amos-1-large, 82.18\% for the zero-shot backbone and 81.97-84.79\% for the other three open models. In a pre-treat setting, half of the choice questions thus receive a direct judgment that is correct 98.96\% of the time, and the uncertain half is routed to a clinician, which is the triage behaviour the rule is designed for. The ranking pools all choice questions, and questions with few options are easier and answered with higher confidence, so they are retained more often. In an agent workflow, the same threshold lets a local decision module answer confident questions and route the rest to a human or a larger model~\citep{interndecision2026}.

\begin{figure}[!t]
\centering
\includegraphics[width=0.75\textwidth]{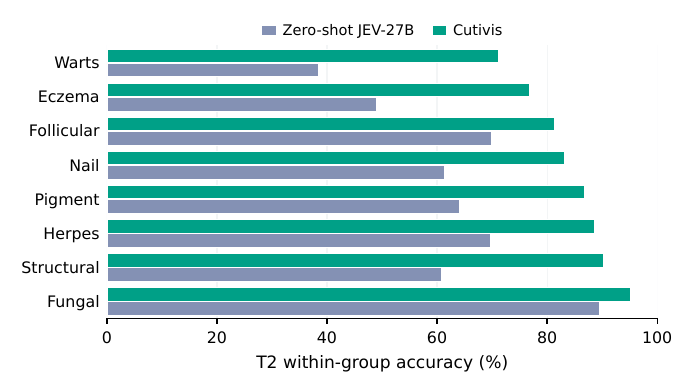}
\caption{T2 within-group accuracy per group (number of validation questions and group size in the labels).}
\label{fig:group}
\end{figure}

\paragraph{Per-group Accuracy and Errors.}\label{sec:group}
As shown in Figure~\ref{fig:group}, within-group accuracy (T2) ranges from 71.1\% on the warts/genital-papule group (15 members, with near-synonyms such as wart vs common wart) to 95.1\% on the fungal group. The gain over the zero-shot backbone is largest where the backbone is weakest: +32.6 points on the warts/genital-papule group (38.5$\to$71.1) and +29.5 on the structural/physical group (60.7$\to$90.2), against +5.5 on the fungal group. The dominant confusions are near-synonymous or clinically adjacent pairs, namely dermatitis$\to$eczema (30 questions), folliculitis$\to$acne (18), wart$\to$common wart (18) and nail dystrophy$\to$onychomycosis (14), so the residual error concentrates on a few label pairs.

\paragraph{Effect of the RLCD Stage.}\label{sec:rl}
The RLCD stage (see Section~\ref{sec:rlcd}) applies group-relative policy optimization~\citep{shao2024grpo} to the candidate distribution of the supervised model, with a group size of 16 and a Brier calibration term in the reward, following the design of the JEV/Valen pipeline~\citep{valen2026}. On validation, this strategy lowers choice accuracy by 0.46 points and yes/no accuracy by 0.18 points, as shown in Table~\ref{tab:rl}. The fitted temperature rises to 3.02 from 1.05 for the supervised model, which indicates that the RLCD model outputs sharper distributions than its accuracy supports. Calibration does not improve in either format: at each model's own fitted temperature, choice ECE rises from 0.92\% to 1.47\% and yes/no ECE from 0.74\% to 0.76\%, with Brier and NLL also higher than for the supervised model.

\begin{table}[!t]\centering\small
\caption{The RLCD stage versus the supervised model on validation. Each model uses the temperature fitted on validation for its own output. Both accuracy and calibration degrade for both question formats.}\label{tab:rl}
\begin{tabular}{llrrrrr}
\toprule
Questions & Model & $T$ & Accuracy & ECE (\%) & Brier & NLL \\
\midrule
Choice & Supervised (Cutivis) & 1.05 & \best{84.66} & \best{0.92} & \best{0.2170} & \best{0.4173} \\
Choice & \;+ RLCD stage & 3.02 & 84.20 & 1.47 & 0.2232 & 0.4408 \\
\midrule
Yes/no & Supervised (Cutivis) & 1.07 & \best{93.73} & \best{0.74} & \best{0.0951} & \best{0.1636} \\
Yes/no & \;+ RLCD stage & 2.76 & 93.55 & 0.76 & 0.0974 & 0.1681 \\
\bottomrule
\end{tabular}
\end{table}

Two observations explain the limited effect. First, the supervised distribution leaves little signal for a group-relative update: for 48.5\% of choice questions the gold probability exceeds 0.95, 55.9\% exceed 0.90, and only 41.8\% fall in the $0.05<u_{\text{gold}}<0.90$ band. When most sampled answers are already correct, group-relative advantages are small~\citep{shao2024grpo}, and the update sharpens existing preferences more than it re-orders candidates. Second, Cutivis is a direct scorer with no rationale to reinforce. For such a model, the expected gradient of RLCD with an explicit distribution equals that of the Brier loss, and RL on a direct scorer did not improve on supervised training with the same labels in our setting~\citep{gao2026rlcd}.
\FloatBarrier
\section{Case Studies}\label{sec:cases}
We show eight interactions that follow how a person might use Cutivis before a treat: verifying a guess about a lesion, choosing among a few candidate conditions, and judging which group a lesion belongs to. The photographs come from the public subset of Derm1M~\citep{yan2025derm1m} and are excluded from the training and validation splits. The Derm1M source label of each photograph is given at the end of the answer line. We map 15 Derm1M disease labels to conditions of our vocabulary (e.g. \emph{verruca vulgaris}~$\to$~common wart, \emph{folliculitis}~$\to$~folliculitis) and generate questions with the same constructors used for validation.

Specifically, each case reproduces one interaction: the user uploads a photograph and asks a question, and Cutivis returns its answer with the calibrated probability. Prompts are shown in English, while the deployed prompts and the vocabulary are in Chinese. Options appear in the order given to the model, and only the top two probabilities are reported. The third box under each answer gives the answer of amos-1-large, the strongest open baseline, to the identical question and photograph and amos-1-large returns no probability.

\medskip
\case{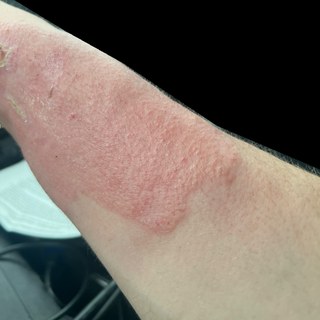}{C1}{[uploads the photo] Is the skin condition in this image tinea corporis?}{\textbf{Yes} (93\%).}{tinea corporis}{\textbf{amos-1-large:} Yes.}{modelbg}
\case{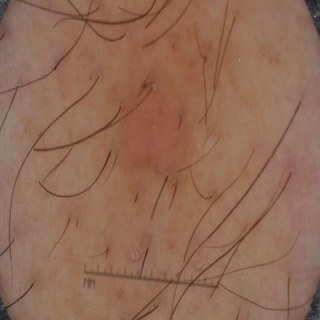}{C2}{[uploads the photo] Which of these 10 conditions does this photo show? \textbf{A.}~plantar wart \quad \textbf{B.}~purpura \quad \textbf{C.}~common wart \quad \textbf{D.}~pearly penile papules \quad \textbf{E.}~exfoliative cheilitis \quad \textbf{F.}~molluscum contagiosum \quad \textbf{G.}~balanitis \quad \textbf{H.}~dermatofibroma \quad \textbf{I.}~Beau's lines \quad \textbf{J.}~eczema}{\textbf{C. common wart} (76\%); next most likely F.~molluscum contagiosum (12\%).}{common wart}{\textbf{amos-1-large:} H.~dermatofibroma.}{otherbg}
\case{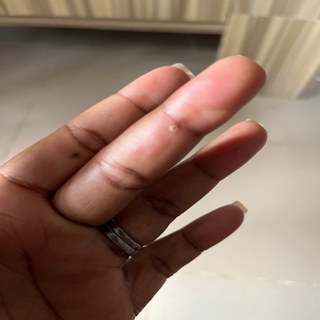}{C3}{[uploads the photo] Which of these 6 conditions does this photo show? \textbf{A.}~impetigo \quad \textbf{B.}~pigmented spots \quad \textbf{C.}~lichen simplex chronicus \quad \textbf{D.}~balanoposthitis \quad \textbf{E.}~furuncle \quad \textbf{F.}~milia}{\textbf{A. impetigo} (51\%); next most likely E.~furuncle (40\%).}{impetigo}{\textbf{amos-1-large:} F.~milia.}{otherbg}
\case{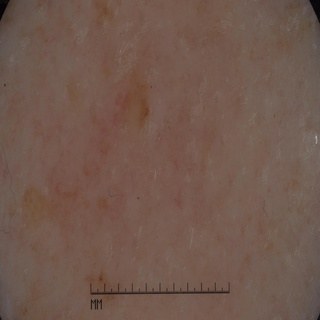}{C4}{[uploads the photo] Which of these 5 conditions does this photo show? \textbf{A.}~vitiligo \quad \textbf{B.}~seborrheic dermatitis \quad \textbf{C.}~melanocytic nevus \quad \textbf{D.}~post-inflammatory leukoderma \quad \textbf{E.}~port-wine stain}{\textbf{C. melanocytic nevus} (89\%); next most likely A.~vitiligo (8\%).}{melanocytic nevus}{\textbf{amos-1-large:} E.~port-wine stain.}{otherbg}
\case{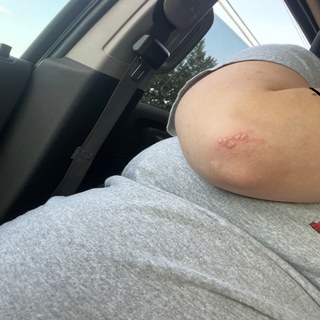}{C5}{[uploads the photo] Which of these 10 conditions does this photo show? \textbf{A.}~pityriasis alba \quad \textbf{B.}~roseola infantum \quad \textbf{C.}~herpes simplex \quad \textbf{D.}~pityriasis rosea \quad \textbf{E.}~callus \quad \textbf{F.}~herpes zoster \quad \textbf{G.}~plantar wart \quad \textbf{H.}~perianal eczema \quad \textbf{I.}~café-au-lait macule \quad \textbf{J.}~genital herpes}{\textbf{C. herpes simplex} (75\%); next most likely F.~herpes zoster (24\%).}{herpes simplex}{\textbf{amos-1-large:} F.~herpes zoster.}{otherbg}
\case{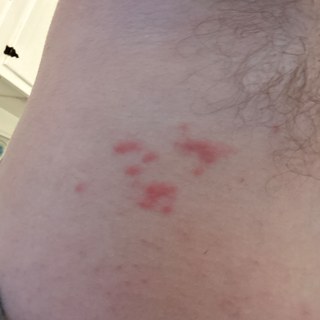}{C6}{[uploads the photo] Is the skin condition in this image folliculitis?}{\textbf{Yes} (80\%).}{folliculitis}{\textbf{amos-1-large:} Yes.}{modelbg}
\case{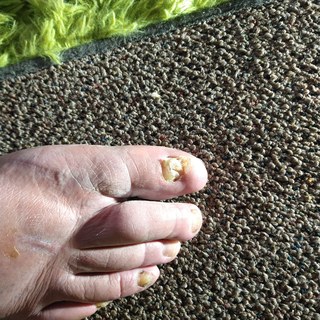}{C7}{[uploads the photo] Which group does this photo belong to? \textbf{A.}~eczema/dermatitis group \quad \textbf{B.}~fungal group \quad \textbf{C.}~follicular/sebaceous group \quad \textbf{D.}~herpes/viral group \quad \textbf{E.}~warts/genital-papule group \quad \textbf{F.}~pigment/vascular group \quad \textbf{G.}~nail-disorder group \quad \textbf{H.}~structural/physical group \quad \textbf{I.}~normal skin}{\textbf{G. nail-disorder group} (72\%); next most likely B.~fungal group (12\%).}{onychomycosis}{\textbf{amos-1-large:} G.~nail-disorder group.}{modelbg}
\case{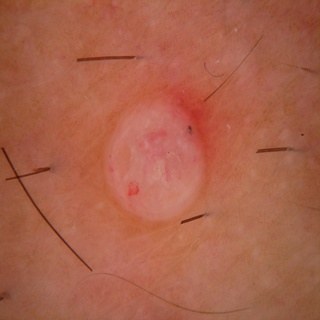}{C8}{[uploads the photo] Which of these 16 conditions does this photo show? \textbf{A.}~oral ulcer \quad \textbf{B.}~scar \quad \textbf{C.}~periungual eczema \quad \textbf{D.}~burn \quad \textbf{E.}~subcutaneous bruising \quad \textbf{F.}~exfoliative cheilitis \quad \textbf{G.}~callus \quad \textbf{H.}~filiform wart \quad \textbf{I.}~molluscum contagiosum \quad \textbf{J.}~folliculitis \quad \textbf{K.}~common wart \quad \textbf{L.}~genital warts \quad \textbf{M.}~preputial edema \quad \textbf{N.}~balanoposthitis \quad \textbf{O.}~plantar wart \quad \textbf{P.}~urticaria}{\textbf{K. common wart} (68\%); next most likely B.~scar (10\%).}{common wart}{\textbf{amos-1-large:} I.~molluscum contagiosum.}{otherbg}

\paragraph{Observations.} Cutivis answers each question in a single pass and attaches a probability to each answer. In these eight interactions, it lies between 0.51 and 0.93, and the runner-up is a clinically adjacent or visually similar label: furuncle behind impetigo (C3), molluscum contagiosum behind common wart (C2), vitiligo behind melanocytic nevus (C4), herpes zoster behind herpes simplex (C5), the fungal group behind the nail-disorder group (C7), and scar behind common wart (C8). amos-1-large answers C1, C6 and C7 correctly and the other five with a different option. C3 obtains a probability of 0.51 and falls below the 0.54 threshold that keeps 90\% of choice questions (Table~\ref{tab:sel}), so a defer rule will hand that case to a clinician instead of answering it.

\section{Conclusion}

In this paper, we present \textbf{Cutivis}, a dermatology decision model that supports pre-treat judgment about whether a dermatological condition needs the intervention of a clinician when the person notice everyday skin problems.
Cutivis answers one closed question about a dermatological photograph per forward pass: it chooses a condition group, selects a condition from a supplied list of at most 16 candidates, or verifies whether the skin is normal, whether the lesion belongs to a group and whether it is a given condition. A supervised stage trains the decision readout, and a slot bias with per-question type temperatures calibrates its confidence. 
On identical questions against the zero-shot backbone, four open decision models and three closed multimodal models, Cutivis achieves the highest overall choice (84.66\%) and yes/no (93.73\%) accuracy, the best result on four of the six tasks and the best calibration on every reported metric. Its calibrated confidence drives an answer-or-defer rule: answering the 50\% most confident choice questions gives 98.96\% accuracy, and the remaining questions are routed to a clinician. Therefore, Cutivis gives patients a reliable first judgment on common dermatological conditions and provides triage and referral a confidence signal for deciding who should be seen, which supports the future exploration about evaluation on independent-site data and audits across skin tones and body parts.

\FloatBarrier

\bibliographystyle{cas-model2-names}
{\small\raggedright\setlength{\bibsep}{2pt}\bibliography{references}}

\end{document}